\documentclass[twocolumn]{article}
\usepackage[T1]{fontenc}
\usepackage{preprint}
\usepackage{microtype}
\usepackage{graphicx,booktabs,multirow,makecell}
\usepackage{xcolor,colortbl}
\usepackage{amsmath,amssymb,mathtools,amsthm}
\usepackage[font=small,labelfont=bf,skip=5pt]{caption}
\usepackage[numbers,sort&compress]{natbib}
\usepackage{xurl}
\usepackage[hidelinks]{hyperref}
\hypersetup{
  pdftitle={OrderAlign: What Does Reasoning Distillation Actually Transfer in No-Reference Image Quality Assessment?},
  pdfauthor={Yu Zhang, Fangchuan Wang, Hongtian Zhao},
  pdfsubject={Preprint},
  pdfkeywords={Image Quality Assessment, Reasoning Distillation, Representation Geometry, Linear Readout}
}
\newcommand{\orderalign}{\textsc{OrderAlign}}
\newcommand{\qinsight}{Q-Insight}
\newcommand{\rali}{RALI}

\newcommand{\koniq}{KonIQ-10k}
\newcommand{\kadid}{KADID-10k}
\newcommand{\spaq}{SPAQ}
\newcommand{\pipal}{PIPAL}
\newcommand{\livewild}{LIVE-Wild}
\newcommand{\agiqa}{AGIQA-3K}
\newcommand{\csiq}{CSIQ}

\newcommand{\plcc}{\ensuremath{\mathrm{PLCC}}}
\newcommand{\srcc}{\ensuremath{\mathrm{SRCC}}}

\definecolor{cOurs}{HTML}{0072B2}
\definecolor{cBase}{HTML}{7F7F7F}
\definecolor{cWarn}{HTML}{E69F00}
\definecolor{cAccent}{HTML}{56B4E9}
\definecolor{cError}{HTML}{D55E00}
\definecolor{cGood}{HTML}{009E73}

\definecolor{RowShade}{HTML}{F2F7FB}
\definecolor{GroupShade}{gray}{0.94}
\newcommand{\best}[1]{\textbf{#1}}
\newcommand{\secondbest}[1]{\underline{#1}}

\newcommand{\src}[1]{}

\graphicspath{{figure/}}

\title{OrderAlign: What Does Reasoning Distillation Actually Transfer\\
in No-Reference Image Quality Assessment?}
\author{%
  \large\bfseries Yu Zhang\textsuperscript{*}\qquad Fangchuan Wang\textsuperscript{*}\qquad Hongtian Zhao\textsuperscript{\(\dagger\)}\\[3pt]
  Xinjiang University\\[1pt]
  \small\href{mailto:zhangyu402826@stu.xju.edu.cn}{\textrm{zhangyu402826@stu.xju.edu.cn}} (Yu Zhang)\qquad
  \href{mailto:zhaohongtian@xju.edu.cn}{\textrm{zhaohongtian@xju.edu.cn}} (Hongtian Zhao)\\[2pt]
  \small\textsuperscript{*}\emph{These authors contributed equally.}\qquad
  \textsuperscript{\(\dagger\)}\emph{Corresponding author.}%
}
\date{}

\newcommand{\doi}[1]{\href{https://doi.org/#1}{doi:\nolinkurl{#1}}}
\begin{document}
\twocolumn[%
\begin{@twocolumnfalse}
\maketitle
\begin{abstract}

Reasoning-based no-reference image quality assessment (NR-IQA) models use multimodal large language models (MLLMs) to generate quality rationales before predicting scores, but this incurs inference-time costs. RALI~\cite{zhao2026rali} addresses this cost by aligning a compact visual encoder with embeddings of teacher-generated rationales, but current studies still lack a clear understanding of how reasoning distillation works. Through controlled rationale editing and representation probing, we find that student performance is largely insensitive to the wording of rationales, even when explicit textual errors are corrected. Meanwhile, evidence indicates that distillation transfers an approximately ordered, low-dimensional quality representation, with image–rationale alignment organizing visual features on a quality-ordered manifold. Existing methods, however, match images instance-wise to equally averaged long-text chunks and rely on discrete prototype readouts, eroding this quality ordering. Guided by this insight, we propose OrderAlign, a general training framework that leaves the teacher’s rationales unchanged: it first weights chunk embeddings by token count to avoid overemphasizing short final chunks, then combines image–text contrastive alignment with a teacher-derived ranking objective, and finally uses ridge regression to predict continuous quality scores directly. Across seven benchmarks, OrderAlign achieves the highest average PLCC and SRCC among the non-MLLM methods we compare. On six unseen datasets, it improves both mean correlations over our RALI reproduction on seven of eight backbones.
\end{abstract}

\vspace{1.3em}
\end{@twocolumnfalse}%
]
\section{Introduction}
No-reference image quality assessment (NR-IQA) predicts perceptual image quality directly from a distorted image, without access to a pristine reference \cite{zhang2023liqe}. Recent multimodal large language models (MLLMs), including Q-Insight and VisualQuality-R1, generate quality rationales before producing a numerical rating and have shown promising cross-dataset generalization \cite{li2025qinsight,wu2025visualqualityr1}. Their autoregressive rationale generation, however, incurs substantial memory and latency costs at inference time. Reasoning distillation offers a way to retain this transferable quality signal in a compact model. RALI follows this direction by aligning a lightweight visual encoder with embeddings of teacher-generated quality rationales from a frozen text encoder, thereby removing text generation from the inference pipeline \cite{zhao2026rali}. This design raises a basic question about which information in the rationales is actually retained by the student.

Teacher-generated rationales may contain claims that remain consistent across repeated generations for the same image but are factually incorrect. If the student primarily learns the literal claims in the rationale, correcting these claims before distillation should improve its quality predictions. However, our analysis across four visual encoders shows that explicitly edited rationales do not yield consistent gains in downstream quality prediction. This result suggests that their transferable signal may lie in a representation that is less sensitive to local wording changes. We therefore examine how quality-relevant information is retained in rationale representations and transferred to visual encoders.

Because human quality ratings are continuous and induce a relative ordering over images, NR-IQA provides a natural setting for this analysis. We therefore use perceptual quality ordering as a common reference across the distillation pipeline. A representation is useful for this purpose when a quality direction can recover the relative order of images from its projections. Inspired by prior work on geometric order learning in IQA and rankability in visual embeddings \cite{shin2024gol,sonthalia2025rankability}, we formulate the analysis at three levels. Does the rationale representation preserve the quality order? Does image--text alignment transfer this order to the visual representation? Can the final readout recover continuous scores from the learned features?

Our controlled experiments reveal four observations spanning three stages at which this order can be weakened. First, correcting stable but incorrect claims does not consistently improve student quality prediction across the evaluated visual encoders. Second, uniform chunk averaging assigns a short trailing chunk the same coefficient as a full chunk, whereas token-count-weighted pooling provides a more stable quality direction. Third, image--rationale matching aligns corresponding samples but does not explicitly constrain the relative order of different images. Finally, with visual features held fixed, ridge regression outperforms the prototype readout on average across the six unseen datasets. Taken together, these results suggest that effective reasoning distillation depends on preserving quality-relevant order during text aggregation, visual alignment, and score readout.

Motivated by these findings, we propose OrderAlign, a reasoning-distillation framework for preserving perceptual quality order in a compact visual representation. OrderAlign uses the existing teacher rationales and offline teacher ratings without modifying or regenerating the teacher text. We aggregate each rationale with token-count-weighted pooling, so that a chunk contributes in proportion to its number of valid tokens. We then apply image--text contrastive alignment to connect visual features with the pooled rationale representations. In parallel, a teacher-derived ranking loss encourages the visual encoder to preserve pairwise quality order without using human MOS during representation alignment. After alignment, we freeze the visual encoder and fit a ridge-regularized linear readout to human MOS, while discarding the temporary alignment modules. At inference time, the model requires only the visual encoder and the learned linear readout.

We train on KonIQ-10k and evaluate on its held-out test split and six unseen IQA benchmarks. On our primary encoder, OrderAlign improves both PLCC and SRCC over our RALI reproduction on all seven datasets while retaining a compact inference pipeline. In addition, the framework covers four vision-language and four vision-only backbones and does not depend on a single visual encoder. Our contributions are threefold. First, we provide a controlled analysis that separates rationale wording, quality-order preservation, and score recovery across the distillation pipeline. Second, we introduce OrderAlign, which combines token-count-weighted rationale pooling, teacher-derived ranking supervision, and ridge-regularized linear readout without modifying teacher-generated rationales. Third, we evaluate the framework across seven IQA benchmarks and eight heterogeneous visual backbones under a common training and evaluation protocol.

\begin{figure*}[t]
    \centering
    \includegraphics[width=0.92\textwidth]{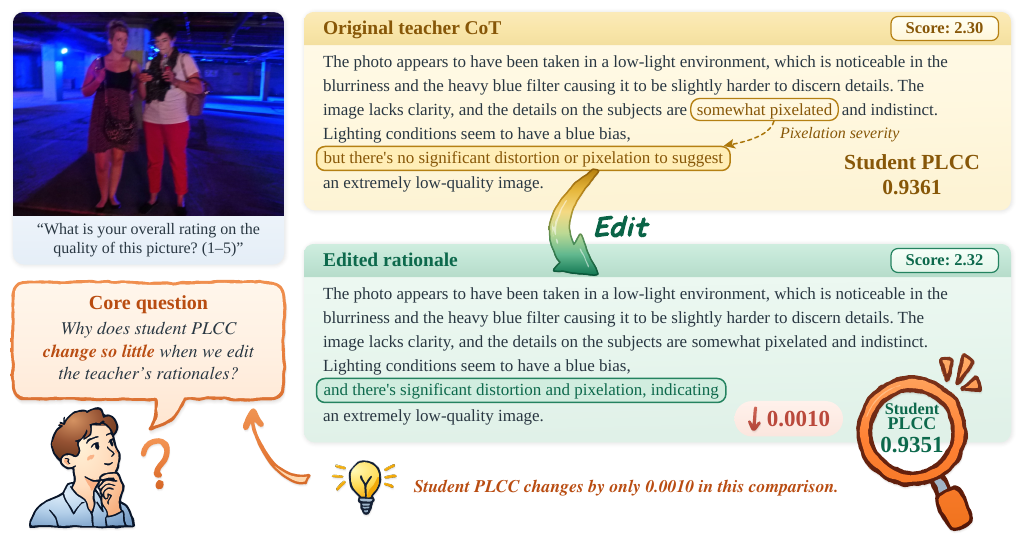}
    \caption{\textbf{Motivation for \orderalign{}.}
    The original teacher-generated rationale describes some
    details as ``somewhat pixelated'' but later reports
    ``no significant distortion or pixelation'' in the same image.
    We edit the latter statement while preserving the rest
    of the rationale.
    In the comparison shown, student PLCC on \koniq{}
    decreases slightly from $0.9361$ with the original rationales
    to $0.9351$ with the edited rationales.
    This observation raises a fundamental question about
    what information the student actually retains from
    the teacher's reasoning.}
    \label{fig:motivation}
\end{figure*}

\section{Related Work}
\label{sec:related_work}

\noindent\textbf{Quality Reasoning and Distillation in NR-IQA.}
Multimodal approaches to image quality assessment (IQA) have explored both numerical quality prediction and natural language explanations of perceptual judgments.
For score prediction, Q-Align uses text-defined rating levels~\citep{wu2024qalign}, while DeQA-Score derives soft labels from distributions of human ratings~\citep{you2025deqascore}.
For descriptive assessment, DepictQA identifies image distortions and explains quality comparisons in natural language~\citep{you2024depictqa}.
More recently, Q-Insight and VisualQuality-R1 have brought these capabilities together by using reinforcement learning to train multimodal large language models (MLLMs) to reason about image quality before assigning a score~\citep{li2025qinsight,wu2025visualqualityr1}.
However, autoregressive rationale generation incurs substantial computational overhead at inference time.
Reasoning distillation offers a way to avoid this overhead by using teacher-generated rationales as additional supervision during training~\citep{zhao2026rali}.
In language model distillation, Distilling Step-by-Step incorporates rationale generation as an auxiliary task alongside label prediction~\citep{hsieh2023distilling}.
The quality of teacher-generated rationales, however, does not necessarily reflect their utility for student learning~\citep{qian2026qualityutility}.
In IQA, RALI transfers Q-Insight's quality reasoning to a compact visual encoder by aligning image features with rationale embeddings produced by a frozen text encoder~\citep{zhao2026rali}.
In this setting, the effect of editing a rationale depends on how the text encoder represents the resulting changes in meaning.
Prior work has shown substantial overlap between affirmative and negated captions in low-dimensional projections of CLIP's text embeddings~\citep{alhamoud2025negation}.
This raises the question of whether correcting stable but incorrect claims in teacher-generated rationales improves downstream quality prediction.

\noindent\textbf{Rationale Length and the Text Encoder.}
Long-CLIP extends the context window by adapting positional embeddings~\citep{zhang2024longclip}.
With a fixed encoder, one can instead encode shorter chunks separately and average their embeddings~\citep{zhu2024longembed}, but uniform averaging gives a short final chunk the same weight as a full one.
Drawing on the notion of rankability~\citep{sonthalia2025rankability}, we further ask how well a linear projection of the pooled embeddings recovers the ordering of images by quality.

\noindent\textbf{Learning to Rank Images by Quality.}
This ordering in the text embeddings need not carry over to the visual features.
A CLIP-style objective rewards correct image--text pairings within a batch~\citep{radford2021clip} but does not explicitly constrain which image should receive the higher score.
To model relative quality explicitly, RankIQA learns from rankings induced by synthetic distortions~\citep{liu2017rankiqa}, while QCN organizes visual features around ordered score pivots~\citep{shin2024gol}.
In distillation, both human ratings and teacher predictions can provide ranking supervision.
LEAF obtains pairwise preferences by asking a multimodal teacher to compare images~\citep{li2026leaf}.
OrderAlign instead derives pairwise targets from the teacher's existing ratings of individual images.
We therefore ask how the visual student benefits from combining ranking supervision with image--rationale alignment.

\noindent\textbf{From Quality Rankings to Continuous Scores.}
An ordering alone leaves the magnitude of score differences unspecified~\citep{shin2024gol}, and fitting a scoring function to recover these differences can itself alter the ranking.
For example, a linear projection of frozen IQA features can yield a higher rank correlation with human ratings than the model's own prediction head~\citep{nema2026direction}.
RALI computes a similarity-weighted average of prototype scores~\citep{zhao2026rali}, whereas CONTRIQUE fits a ridge regressor to frozen features~\citep{madhusudana2022contrique}.
Taken together, these findings suggest that the choice of readout can substantially affect the final quality predictions.

\begin{figure*}[t]
  \centering
  \includegraphics[width=\textwidth]
  {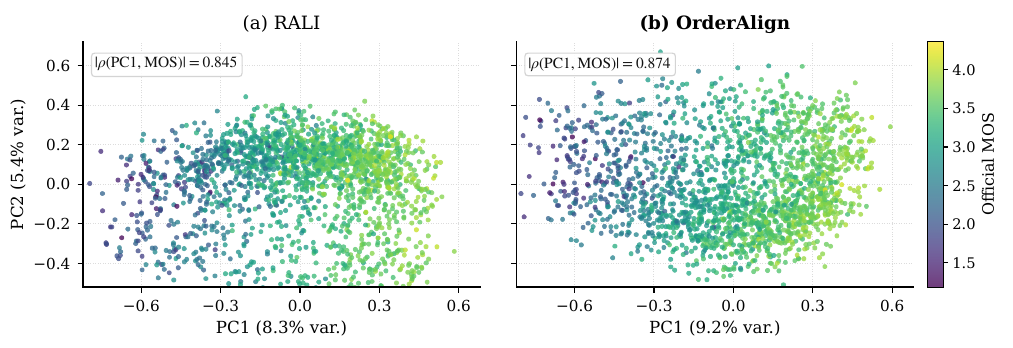}
  \caption{PCA of frozen visual features on the
  \koniq{} test split for (a) \rali{} and
  (b) \orderalign{}.
  Color denotes human MOS.
  Each panel reports the absolute rank correlation
  between PC1 and MOS.}
  \label{fig:manifold}
\end{figure*}

\begin{figure*}[t]
  \centering
  \includegraphics[width=\textwidth]
  {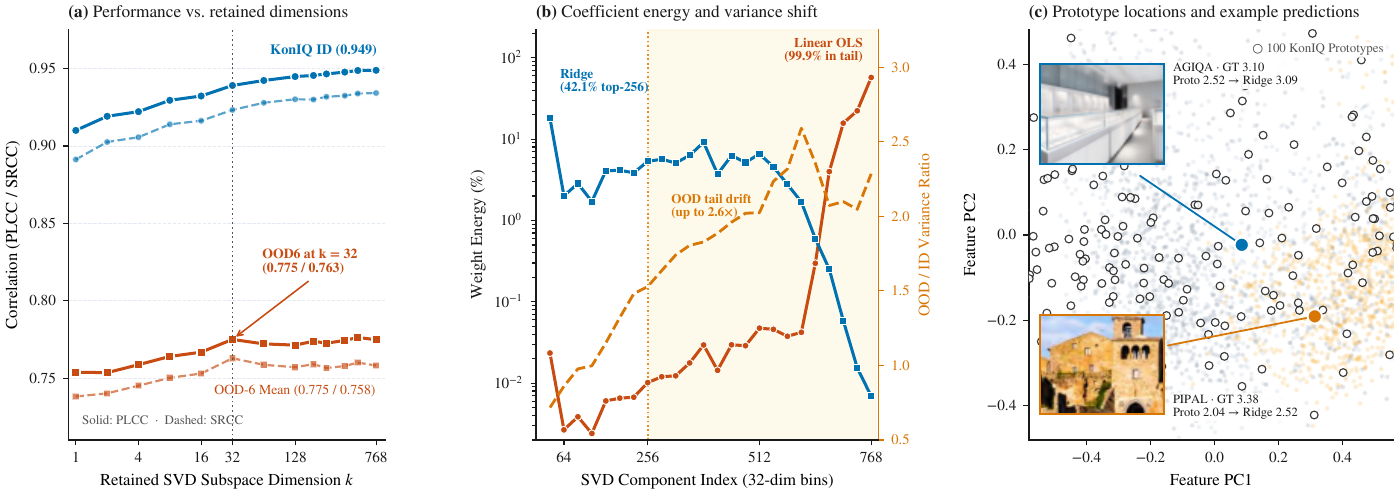}
  \caption{Readout behavior under distribution shift.
  (a) PLCC and SRCC as a function of the number of retained singular directions.
  (b) Coefficient energy for OLS and ridge regression (left axis) and the OOD-to-ID variance ratio (right axis), grouped in bins of 32 singular directions.
  (c) Prototype locations and example predictions
  for \agiqa{} and \pipal{}.}
  \label{fig:spectral}
\end{figure*}

\section{What Does Reasoning Distillation Actually Transfer?}
\label{sec:analysis}

Using the official \qinsight{} checkpoint~\citep{li2025qinsight} and the default sampling protocol on \koniq{}~\citep{hosu2020koniq}, we examine three aspects of reasoning distillation, namely the construction of text targets, the geometry of visual representations, and the readout of quality scores.

\paragraph{Recurring teacher errors and edit sensitivity.}

When we sample multiple rationales from \qinsight{} for the same image using independent random seeds, we observe polarity reversals and inconsistent descriptions of distortion severity, with some errors persisting even after majority voting. If these errors limit distillation, correcting them should improve quality prediction. To test this, we correct negation and polarity conflicts in the \koniq{} training rationales and train matched students on the original and edited texts. Figure~\ref{fig:motivation} illustrates an edit to the teacher's description of pixelation severity. In the comparison shown, student PLCC changes by only $0.0010$. We repeat this comparison across four vision--language encoders that differ in model size, context length, and pretraining objective. Neither the prototype-based nor the linear readout shows consistent gains from editing. \emph{What quality information, then, does the student retain from the teacher's rationales, and where can it be lost?}

\paragraph{Probing the frozen text encoder.}

To understand why editing yields no consistent gains, we probe the frozen text encoder. With uniform chunk averaging, the mean cosine distance between the original and edited rationale embeddings is only $0.0076$, indicating little change in the alignment targets. Prior work likewise reports overlap between affirmative and negated captions in projections of CLIP text embeddings~\citep{alhamoud2025negation}.

\begin{figure*}[t]
    \centering
    \includegraphics[width=0.92\textwidth]{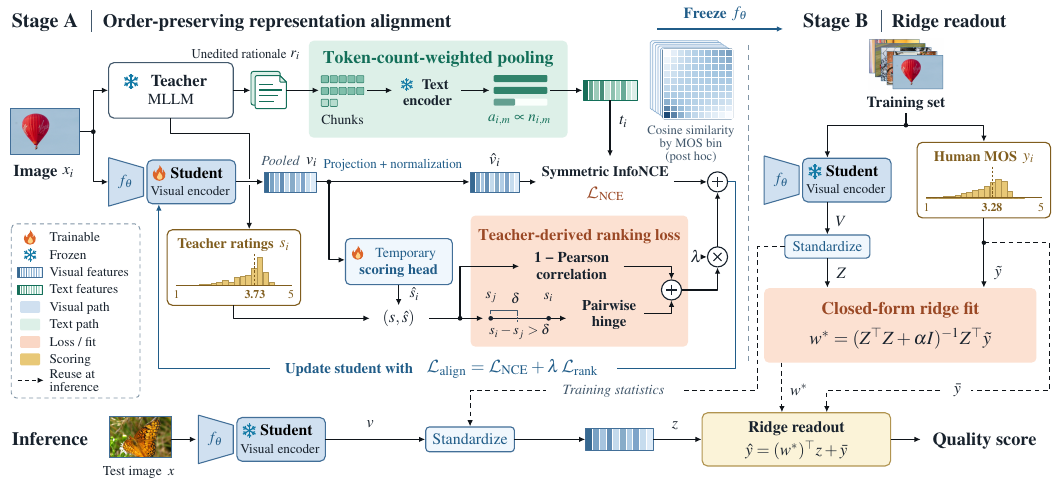}
    \caption{\textbf{Overview of the \orderalign{} framework.}
    In Stage~A, the student aligns visual features with embeddings of unedited teacher rationales
    and learns to rank images using offline teacher ratings.
    Stage~A uses no human MOS for training. The MOS-binned similarity matrix is shown only for post hoc analysis.
    In Stage~B, we freeze the visual encoder and fit a ridge-regularized linear readout to human MOS.
    At inference, we apply the fitted readout to the preprocessed features of the frozen visual encoder.}
    \label{fig:overview}
\end{figure*}

\paragraph{Pooling long rationales.}

We further ask how well these alignment targets predict image quality. In our linear prediction test, rationale embeddings are less predictive of image quality than the teacher's numerical ratings ($0.869/0.848$ vs.\ $0.941/0.930$ in PLCC/SRCC). To investigate this gap, we inspect the tokenized rationales. The token counts show that most rationales exceed the text encoder's maximum context length. We split these rationales into chunks, encode each chunk separately, and average the resulting embeddings~\citep{zhu2024longembed}. The final chunk can be much shorter than the preceding chunks. Uniform averaging assigns the short final chunk the same weight as a full-length chunk. In a separate comparison, we keep the text fixed and weight each chunk in proportion to its number of valid tokens. Reweighting the chunks produces a larger shift in the target embeddings than editing the text does (mean cosine distance of $0.0260$ vs.\ $0.0076$). This weighting scheme also partially closes the prediction gap, raising PLCC/SRCC to $0.879/0.857$.

\paragraph{Quality order in visual representations.}

We next ask whether aligning images with these targets helps the student rank images by quality. The contrastive objective rewards correct image--text pairings~\citep{radford2021clip} but does not explicitly constrain pairwise quality order. To probe this ordering~\citep{shin2024gol,sonthalia2025rankability}, we apply principal component analysis (PCA) to frozen visual features of \koniq{} test images without using human mean opinion scores (MOS) to fit the projection. In the two-dimensional projection (Figure~\ref{fig:manifold}), the first principal component (PC1) already orders images approximately by quality. Compared with \rali{}, \orderalign{} increases the fraction of variance explained by PC1 from $8.3\%$ to $9.2\%$ and the absolute Spearman correlation between PC1 and MOS from $0.845$ to $0.874$. This suggests that a single direction captures part of the quality ordering in the distilled features. By ablating the two alignment signals separately, we find that contrastive image--rationale matching supports cross-domain generalization, whereas teacher-derived ranking supervision strengthens the quality ordering in the visual features without the source-domain overfitting observed with direct MOS supervision during alignment.

\paragraph{Score readout under distribution shift.}

However, an ordering alone does not determine the magnitude of score differences~\citep{shin2024gol}. Even with identical frozen visual features, performance on unseen datasets varies across scoring heads (Table~\ref{tab:readout}). First, RALI computes a similarity-weighted average of prototype scores~\citep{zhao2026rali}, whereas the kernel estimators we evaluate assign weights to retrieved neighbors. For the two examples in Figure~\ref{fig:spectral}(c), ridge regression yields predictions closer to the human ratings than the prototype readout does. Ridge regression outperforms the prototype-based readout even when both use the same $\ell_2$-normalized features, indicating that normalization alone does not explain the difference. Second, to examine the role of regularization, we measure domain shift along the singular directions of the training feature matrix (Figure~\ref{fig:spectral}a--b). Performance on unseen datasets quickly reaches a plateau as we retain more leading singular directions. Under domain shift, projected variance increases substantially along directions with small singular values. Ordinary least squares (OLS) concentrates much of its coefficient energy in these tail directions, potentially increasing sensitivity to distribution shift at test time. Relative to ordinary least squares, ridge regression shrinks coefficients more strongly along directions with smaller singular values~\citep{hastie2020ridge}. We observe less coefficient energy in the tail with ridge regression. Taken together, these results suggest that the student learns an approximate ordering of images by quality. Token-count weighting narrows the prediction gap at the text stage, ranking supervision strengthens the ordering, and ridge regression helps recover continuous scores under distribution shift.

\section{Method}
\label{sec:method}

Building on the analysis in Section~\ref{sec:analysis}, we introduce \orderalign{} (Figure~\ref{fig:overview}), a two-stage framework for reasoning distillation in NR-IQA.
For each training image $x_i$, we use the original teacher-generated rationale $r_i$ and the teacher's mean rating $s_i$, computed offline.
We first train the visual encoder to align image features with rationale embeddings and to preserve the pairwise quality order induced by the teacher ratings.
We then freeze the visual encoder and fit a ridge-regularized linear readout to the mean opinion scores (MOS) $y_i \in [1, 5]$ obtained from human ratings.

\subsection{Token-Count-Weighted Pooling}
\label{sec:method_pool}

We split each rationale $r_i$ into $M_i$ consecutive chunks $\{c_{i,m}\}_{m=1}^{M_i}$ that fit within the context window of the frozen text encoder $g_{\text{txt}}$.
Let $n_{i,m}$ denote the number of valid tokens in $c_{i,m}$.
For comparison, uniform averaging yields the rationale embedding
\begin{equation}
t_i^{\text{eq}} = \frac{1}{M_i} \sum_{m=1}^{M_i} g_{\text{txt}}(c_{i,m}).
\label{eq:eq_pool}
\end{equation}
This assigns the same weight to a short final chunk and a full-length chunk.
By contrast, \orderalign{} weights each chunk embedding in proportion to the number of valid tokens in the chunk and normalizes the weighted sum to unit length,
\begin{equation}
\tilde{t}_i = \sum_{m=1}^{M_i} \frac{n_{i,m}}{\sum_{j=1}^{M_i} n_{i,j}}\, g_{\text{txt}}(c_{i,m}), \qquad
t_i = \frac{\tilde{t}_i}{\|\tilde{t}_i\|_2}.
\label{eq:len_pool}
\end{equation}
When $M_i = 1$, this reduces to normalizing a single chunk embedding~(Equation~\eqref{eq:len_pool}).
The same pooling rule automatically accommodates different context lengths without modifying the rationale text.

\subsection{Contrastive Alignment and Ranking}
\label{sec:method_stagea}

Let $v_i = f_\theta(x_i) \in \mathbb{R}^{d}$ denote the pooled visual feature of image $x_i$.
We project $v_i$ into the text embedding space and normalize the projected vector to unit length, yielding $\hat{v}_i$.
For each minibatch $\mathcal{B}$, we minimize the symmetric image--text contrastive loss $\mathcal{L}_{\text{NCE}}$ over the paired embeddings $\{(\hat{v}_i, t_i)\}_{i \in \mathcal{B}}$~\cite{radford2021clip}.

This loss encourages the model to match each image to its rationale but does not explicitly specify which of two images should receive the higher score.
To learn this ordering, we apply a temporary linear scoring head to the unprojected feature $v_i$, yielding $\hat{s}_i = u^\top v_i + b_s$.
Let $\hat{\mathbf{s}}$ and $\mathbf{s}$ denote the vectors of student predictions and teacher ratings in $\mathcal{B}$, respectively.
We use the teacher ratings to form the set of ordered image pairs $\mathcal{P} = \{(i,j) \in \mathcal{B}^2 \mid s_i - s_j > \delta\}$ and combine a Pearson correlation loss over the minibatch with a pairwise ranking hinge loss on $\mathcal{P}$~\cite{liu2017rankiqa}.
When $\mathcal{P} \ne \varnothing$ and both score vectors have nonzero variance, the ranking loss is
\begin{equation}
\begin{aligned}
    \mathcal{L}_{\text{rank}}(\mathcal{B}) &= \bigl(1 - \operatorname{Pearson}(\hat{\mathbf{s}}, \mathbf{s})\bigr) \\
    &\quad + \frac{1}{|\mathcal{P}|} \sum_{(i,j)\in\mathcal{P}} \max\bigl(0,\; \delta - (\hat{s}_i - \hat{s}_j)\bigr).
\end{aligned}
\label{eq:rank_loss}
\end{equation}
The first term encourages high Pearson correlation between student and teacher scores within the minibatch, while the second penalizes selected pairs whose predicted score difference falls below the margin $\delta$.

The overall alignment objective is
\begin{equation}
\mathcal{L}_{\text{align}} = \mathcal{L}_{\text{NCE}} + \lambda\, \mathcal{L}_{\text{rank}},
\label{eq:stagea_loss}
\end{equation}
where $\lambda$ controls the contribution of the ranking loss.
After alignment, we freeze $f_\theta$ and discard the text encoder and the temporary scoring head.

\subsection{Ridge-Regularized Linear Readout}
\label{sec:method_stageb}

Adding a constant to all student scores leaves $\mathcal{L}_{\text{rank}}$ unchanged, so the ranking loss alone cannot determine the absolute score level.
To map the frozen visual features to the MOS scale, we fit a ridge regressor as in CONTRIQUE~\cite{madhusudana2022contrique}.
We stack the feature vectors $v_i^\top$ of the $N$ training images as rows of $V \in \mathbb{R}^{N \times d}$.
By default, we standardize each column of $V$ using its training mean and standard deviation to obtain $Z$.
We center the MOS vector $\mathbf{y}$ by subtracting its training mean $\bar{y}$, giving $\tilde{\mathbf{y}} = \mathbf{y} - \bar{y}\mathbf{1}$.
Let $Z = \sum_{k=1}^{r_Z} \sigma_k p_k q_k^\top$ be the compact singular value decomposition of $Z$, where $r_Z = \operatorname{rank}(Z)$.
The ridge regression problem admits the closed-form solution~\cite{hastie2020ridge}
\begin{equation}
\begin{aligned}
    w^* &= \arg\min_{w \in \mathbb{R}^{d}} \bigl\{\|Z w - \tilde{\mathbf{y}}\|_2^2 + \alpha \|w\|_2^2\bigr\} \\
    &= \sum_{k=1}^{r_Z} \frac{\sigma_k}{\sigma_k^2 + \alpha} (p_k^\top \tilde{\mathbf{y}})\, q_k.
\end{aligned}
\label{eq:ridge}
\end{equation}
We select the regularization parameter $\alpha > 0$ by five-fold cross-validation on the training split.

Relative to the minimum-norm least-squares solution, ridge regression scales the coefficient along $q_k$ by $\sigma_k^2/(\sigma_k^2 + \alpha)$.
Thus, coefficients associated with smaller singular values shrink more in relative terms~(Equation~\eqref{eq:ridge}).

At inference, we extract the visual feature in a single forward pass through $f_\theta$ and apply the same preprocessing used to fit the readout, yielding $z$.
The predicted quality score is $\hat{y} = (w^*)^\top z + \bar{y}$.

\subsection{Multi-Backbone Instantiation and Training Paradigm Comparison}
\label{sec:method_multi}

\paragraph{Adapting \orderalign{} to Different Visual Backbones.}
\orderalign{} supports both vision--language and vision-only encoders without modifying the backbone architecture.
For vision--language models, we use each model's frozen text encoder and native visual projection during alignment.
The pooling rule in Equation~\eqref{eq:len_pool} automatically adapts to each text encoder's context window.
With feature-wise standardization, the readout can still exploit magnitude cues learned during contrastive alignment.
For vision-only backbones, we learn a temporary linear projection $P_\phi \colon \mathbb{R}^{d} \to \mathbb{R}^{d_{\text{txt}}}$ that maps visual features into the embedding space of a shared frozen text encoder.
We discard $P_\phi$ after alignment.
For hierarchical or convolutional vision-only backbones, a variant replaces feature-wise standardization with per-image $\ell_2$ normalization before ridge regression~(Equation~\eqref{eq:ridge}).

\paragraph{Comparison with Prior IQA Methods.}
In terms of training objectives and sources of supervision, \orderalign{} differs systematically from three existing IQA paradigms.
First, unlike regressors trained end to end on human MOS, \orderalign{} separates MOS-free representation alignment from closed-form score calibration using source-domain MOS.
Second, in contrast to MLLM-based evaluators such as Q-Align~\cite{wu2024qalign}, DeQA-Score~\cite{you2025deqascore}, \qinsight{}~\cite{li2025qinsight}, and VisualQuality-R1~\cite{wu2025visualqualityr1}, \orderalign{} distills the teacher's perceptual ordering offline and requires neither autoregressive decoding nor text encoding at inference.
Third, among distillation methods, CSIQA trains the student with human quality scores and teacher-generated pseudo-labels~\cite{li2024csiqa}, while SHDIQA uses human quality scores and aligns the pairwise affinity matrices of the student and teacher during visual encoder training~\cite{li2025shdiqa}.
By contrast, representation alignment in \orderalign{} is both MOS-free and architecture-agnostic.
For \rali{}~\cite{zhao2026rali}, our closest baseline, we average chunk embeddings uniformly, use a purely contrastive objective for alignment, and fine-tune prototypes initialized by bucketed $k$-means.
\orderalign{} instead uses token-count-weighted pooling, jointly optimizes the contrastive and teacher-derived ranking losses, and replaces prototype scoring with spectrally regularized linear regression solved in closed form.
This eliminates prototype fine-tuning and substantially reduces the number of readout parameters relative to our \rali{} baseline.

\section{Experiments}
\label{sec:experiments}
We first examine whether \orderalign{} ranks images from six unseen datasets more consistently with human judgments than our reproduction of \rali{}~\citep{zhao2026rali} does.
To assess the contribution of the readout, we replace the prototype readout in our \rali{} implementation with ridge regression and repeat the comparison across eight visual backbones.
We then compare readouts on frozen features and examine the effects of rationale pooling and ranking supervision.

\begin{table*}[t]
\centering
\caption{\textbf{Single-dataset cross-benchmark comparison trained solely on \koniq{} (PLCC / SRCC).} Best and second-best results among lightweight non-MLLM methods are shown in \best{bold} and \secondbest{underlined} type. $^\ast$Teacher model; $^\dagger$matched reproduction under our protocol.}
\label{tab:main}
\setlength{\tabcolsep}{3.4pt}
\footnotesize
\renewcommand{\arraystretch}{0.85}
\resizebox{\textwidth}{!}{%
\begin{tabular}{llcccccccc}
\toprule
& & \multicolumn{3}{c}{Authentic} & \multicolumn{3}{c}{Synthetic \& Restoration} & AIGC & Overall \\
\cmidrule(lr){3-5}\cmidrule(lr){6-8}\cmidrule(lr){9-9}\cmidrule(lr){10-10}
Category & Method & \koniq{} & \spaq{} & \livewild{} & \kadid{} & \csiq{} & \pipal{} & \agiqa{} & Avg7 \\
\midrule
& C2Score \cite{zhu2024compare2score} & 0.923 / 0.910 & 0.867 / 0.860 & 0.786 / 0.772 & 0.500 / 0.453 & 0.735 / 0.705 & 0.354 / 0.342 & 0.777 / 0.671 & 0.706 / 0.673 \\
& Q-Align \cite{wu2024qalign} & 0.941 / 0.940 & 0.886 / 0.887 & 0.853 / 0.860 & 0.674 / 0.684 & 0.671 / 0.737 & 0.403 / 0.419 & 0.772 / 0.735 & 0.743 / 0.752 \\
& DeQA-Score \cite{you2025deqascore} & 0.953 / 0.941 & 0.895 / 0.896 & 0.892 / 0.879 & 0.694 / 0.687 & 0.787 / 0.744 & 0.472 / 0.478 & 0.809 / 0.729 & 0.786 / 0.765 \\
& VisualQuality-R1 \cite{wu2025visualqualityr1} & 0.923 / 0.908 & 0.891 / 0.892 & 0.874 / 0.849 & 0.712 / 0.711 & 0.712 / 0.662 & 0.441 / 0.438 & 0.822 / 0.767 & 0.768 / 0.747 \\
\multirow{-5}{*}{\textit{7B MLLM}} & \qinsight{}$^\ast$ \cite{li2025qinsight} & 0.933 / 0.916 & 0.907 / 0.905 & 0.893 / 0.865 & 0.742 / 0.736 & 0.870 / 0.824 & 0.486 / 0.474 & 0.811 / 0.764 & 0.806 / 0.783 \\
\midrule
& NIQE \cite{mittal2013niqe} & 0.533 / 0.530 & 0.679 / 0.664 & 0.493 / 0.449 & 0.468 / 0.405 & 0.718 / 0.628 & 0.195 / 0.161 & 0.560 / 0.533 & 0.521 / 0.481 \\
& MUSIQ \cite{ke2021musiq} & 0.924 / \secondbest{0.929} & 0.868 / 0.863 & 0.789 / 0.830 & 0.575 / 0.556 & 0.771 / 0.710 & 0.431 / 0.431 & 0.722 / 0.630 & 0.726 / 0.707 \\
& MANIQA \cite{yang2022maniqa} & 0.895 / 0.849 & 0.864 / 0.768 & 0.805 / 0.849 & 0.654 / 0.499 & 0.719 / 0.623 & 0.419 / 0.457 & 0.685 / \secondbest{0.723} & 0.720 / 0.681 \\
& CLIP-IQA+ \cite{wang2023clipiqa} & 0.909 / 0.834 & 0.866 / 0.758 & 0.832 / 0.832 & 0.653 / 0.465 & 0.772 / 0.627 & 0.427 / 0.452 & 0.736 / 0.636 & 0.742 / 0.658 \\
\multirow{-5}{*}{\textit{Non-MLLM}} & LIQE \cite{zhang2023liqe} & 0.901 / 0.895 & 0.860 / 0.862 & 0.842 / 0.865 & \secondbest{0.720} / \best{0.735} & 0.782 / \best{0.808} & 0.480 / 0.501 & 0.739 / 0.697 & 0.761 / 0.766 \\
\midrule
& \rali{} \cite{zhao2026rali} & \secondbest{0.939} / 0.922 & 0.897 / \secondbest{0.897} & \secondbest{0.896} / \secondbest{0.876} & \best{0.723} / \secondbest{0.725} & \best{0.828} / \secondbest{0.788} & \best{0.527} / \best{0.528} & \secondbest{0.779} / 0.715 & \secondbest{0.798} / \secondbest{0.779} \\
& \rali{}$^\dagger$ & 0.936 / 0.919 & \secondbest{0.898} / 0.894 & 0.870 / 0.863 & 0.695 / 0.709 & 0.802 / 0.772 & 0.429 / 0.450 & 0.746 / 0.697 & 0.768 / 0.758 \\
\rowcolor{RowShade} \cellcolor{white}\multirow{-3}{*}{\textit{Distilled}} & \textbf{\orderalign{}} & \best{0.949} / \best{0.934} & \best{0.905} / \best{0.907} & \best{0.902} / \best{0.883} & 0.699 / 0.716 & \secondbest{0.808} / 0.784 & \secondbest{0.525} / \secondbest{0.525} & \best{0.809} / \best{0.733} & \best{0.800} / \best{0.783} \\
\bottomrule
\end{tabular}%
}
\end{table*}

\begin{table*}[tb]
\centering
\caption{\textbf{Cross-backbone generality across eight visual architectures (PLCC / SRCC).} Comparing RALI$^\dagger$, Raw+R (RALI$^\dagger$ features with ridge readout), and full \orderalign{} separates readout gains from alignment gains. Pure vision backbones attach a temporary linear projector only during Stage A.}
\label{tab:cross8}
\setlength{\tabcolsep}{3.4pt}
\footnotesize
\renewcommand{\arraystretch}{0.85}
\resizebox{\textwidth}{!}{%
\begin{tabular}{llc|ccc|ccc|c}
\toprule
& & & \multicolumn{3}{c|}{\koniq{} In-Domain} & \multicolumn{3}{c|}{OOD6 Macro Average} & Avg7 Gain \\
Family & Backbone & Params & RALI$^\dagger$ & Raw+R & \orderalign{} & RALI$^\dagger$ & Raw+R & \orderalign{} & vs. RALI$^\dagger$ \\
\midrule
& CLIP-ViT-L/14@336 & 304M & 0.936 / 0.919 & 0.943 / 0.926 & \textbf{0.949 / 0.934} & 0.740 / 0.731 & \textbf{0.775 / 0.760} & \textbf{0.775} / 0.758 & \textbf{+0.032 / +0.025} \\
& CLIP-ViT-B/16 & 86M & 0.920 / 0.896 & 0.928 / 0.909 & \textbf{0.934 / 0.916} & 0.722 / 0.706 & 0.741 / 0.729 & \textbf{0.751 / 0.741} & \textbf{+0.027 / +0.032} \\
& Long-CLIP-L & 304M & 0.925 / 0.905 & 0.933 / 0.914 & \textbf{0.940 / 0.925} & 0.727 / 0.714 & 0.753 / 0.739 & \textbf{0.755 / 0.741} & \textbf{+0.026 / +0.026} \\
\multirow{-4}{*}{\textit{VL}} & SigLIP2-L/16@384 & 316M & 0.920 / 0.900 & 0.933 / 0.917 & \textbf{0.944 / 0.931} & 0.744 / 0.732 & \textbf{0.763 / 0.744} & 0.760 / \textbf{0.744} & \textbf{+0.017 / +0.015} \\
\midrule
& ConvNeXt-B@384 & 88M & 0.905 / 0.882 & 0.910 / 0.895 & \textbf{0.922 / 0.909} & 0.677 / 0.651 & 0.674 / 0.647 & \textbf{0.691 / 0.663} & \textbf{+0.014 / +0.014} \\
& DINOv2-L/14@336 & 304M & 0.906 / 0.887 & 0.913 / 0.892 & \textbf{0.925 / 0.909} & 0.671 / 0.643 & 0.689 / 0.657 & \textbf{0.691 / 0.663} & \textbf{+0.020 / +0.021} \\
& Swin-B@384 & 87M & 0.914 / 0.891 & 0.921 / 0.903 & \textbf{0.930 / 0.912} & 0.695 / 0.663 & 0.707 / 0.682 & \textbf{0.714 / 0.693} & \textbf{+0.019 / +0.029} \\
\multirow{-4}{*}{\textit{Pure Vision}} & ResNet-50 & 24M & 0.879 / 0.841 & 0.892 / 0.866 & \textbf{0.901 / 0.880} & \textbf{0.647 / 0.616} & 0.644 / \textbf{0.616} & 0.638 / 0.615 & -0.004 / +0.005 \\
\midrule
\rowcolor{RowShade} \cellcolor{white}\textit{Overall} & \textbf{8-Backbone Mean} & --- & 0.913 / 0.890 & 0.922 / 0.903 & \textbf{0.931 / 0.914} & 0.703 / 0.682 & 0.718 / 0.697 & \textbf{0.722 / 0.702} & \textbf{+0.019 / +0.021} \\
\bottomrule
\end{tabular}%
}
\end{table*}

\subsection{Experimental Setup}
\label{sec:exp_setup}
We train \orderalign{} and reproduce \rali{} using only the official training split of \koniq{}~\citep{hosu2020koniq}.
We use the validation split only to evaluate model checkpoints.
We evaluate both models on the held-out \koniq{} test split and six unseen IQA datasets without further training.
\koniq{}, \spaq{}~\citep{fang2020spaq}, and \livewild{}~\citep{ghadiyaram2016livewild} contain images captured in the wild, whereas \kadid{}~\citep{lin2019kadid} and \csiq{}~\citep{larson2010csiq} contain synthetically distorted images.
\pipal{}~\citep{gu2020pipal} includes images processed by restoration algorithms, and \agiqa{}~\citep{li2024agiqa} contains AI-generated images.

For each dataset, we report the Pearson linear correlation coefficient (\plcc{}) and the Spearman rank-order correlation coefficient (\srcc{}) between model predictions and subjective quality scores.
For models we evaluate ourselves, we compute \plcc{} on each dataset's original score scale without fitting a nonlinear mapping to the predictions.
For each metric, OOD6 and Avg7 denote the unweighted means over the six unseen datasets and all seven datasets, respectively.

We use a frozen \qinsight{}-7B teacher~\citep{li2025qinsight} to generate quality rationales and ratings offline for the \koniq{} training images.
During alignment, \orderalign{} derives pairwise ranking targets from the teacher's ratings of individual images.
After alignment, we freeze the visual encoder and fit a ridge-regularized linear readout to human mean opinion scores (MOS).

Our primary visual encoder is CLIP-ViT-L/14@336~\citep{radford2021clip}.
The other three vision-language backbones are CLIP-ViT-B/16, Long-CLIP-L~\citep{zhang2024longclip}, and SigLIP2-L/16@384~\citep{tschannen2025siglip2}.
The four vision-only backbones are ConvNeXt-B@384~\citep{liu2022convnext}, DINOv2-L/14@336~\citep{oquab2024dinov2}, Swin-B@384~\citep{liu2021swin}, and ResNet-50~\citep{he2016resnet}.

We denote our reproduction of \rali{} by \rali{}$^{\dagger}$ and use the same data splits and training schedule as for \orderalign{}.
For the published baselines, including \rali{}, we use the results reported in Table~2 of \citet{zhao2026rali}.

\begin{table*}[t]
\centering
\caption{\textbf{Simple spectral linear heads outperform complex readouts on frozen \orderalign{} features (PLCC / SRCC).} Across the primary encoder and vision-language group, closed-form ridge heads with a few hundred weights surpass nonlinear MLPs, prototypes, and kernel heads by avoiding unseen domain overfitting, whereas spherical normalization stabilizes pure vision backbones.}
\label{tab:readout}
\setlength{\tabcolsep}{4.4pt}
\footnotesize
\renewcommand{\arraystretch}{0.85}
\resizebox{\textwidth}{!}{%
\begin{tabular}{llrccccc}
\toprule
& & & \multicolumn{3}{c}{Primary Visual Encoder} & \multicolumn{2}{c}{Cross-Backbone Avg7} \\
\cmidrule(lr){4-6}\cmidrule(lr){7-8}
Category & Readout Head & Params & \koniq{} & OOD6 & Avg7 & VL-4 Mean & PV-4 Mean \\
\midrule
& Cosine $k$NN & 5.4M & 0.891 / 0.867 & 0.733 / 0.721 & 0.755 / 0.742 & --- & --- \\
& RBF SVR & 2.6M & 0.945 / 0.931 & 0.744 / 0.736 & 0.772 / 0.764 & --- & --- \\
\multirow{-3}{*}{\textit{Local / Kernel}} & RALI Prototype & 522K & 0.941 / 0.925 & 0.756 / 0.741 & 0.782 / 0.768 & 0.766 / 0.751 & 0.714 / 0.686 \\
\midrule
& 2-Layer MLP Std & 197K & 0.948 / 0.932 & 0.768 / 0.751 & 0.794 / 0.777 & 0.783 / 0.769 & 0.719 / 0.691 \\
\multirow{-2}{*}{\textit{Nonlinear}} & 2-Layer MLP L2 & 197K & 0.946 / 0.930 & 0.770 / 0.753 & 0.795 / 0.779 & 0.781 / 0.765 & \textbf{0.727 / 0.698} \\
\midrule
& Linear OLS & 769 & 0.948 / 0.933 & 0.769 / 0.750 & 0.794 / 0.776 & 0.782 / 0.767 & 0.713 / 0.687 \\
\multirow{-2}{*}{\textit{Unreg. / Iter.}} & Rank-Linear L2 & 769 & 0.944 / 0.929 & 0.768 / 0.750 & 0.793 / 0.776 & 0.779 / 0.763 & 0.723 / 0.696 \\
\midrule
& Ridge L2 Sphere & 769 & 0.945 / 0.929 & 0.766 / 0.749 & 0.791 / 0.775 & 0.779 / 0.763 & 0.724 / 0.697 \\
\rowcolor{RowShade} \cellcolor{white} & Top-32 SVD Ridge & 33 & 0.939 / 0.923 & 0.775 / \textbf{0.763} & 0.798 / \textbf{0.786} & --- & --- \\
\rowcolor{RowShade} \cellcolor{white} & PCA-512 Ridge & 513 & 0.948 / 0.933 & \textbf{0.776} / 0.759 & \textbf{0.801} / 0.784 & \textbf{0.787 / 0.772} & 0.712 / 0.688 \\
\rowcolor{RowShade} \cellcolor{white} & Ridge Raw & 769 & \textbf{0.949 / 0.934} & 0.775 / 0.759 & 0.800 / 0.784 & 0.786 / \textbf{0.772} & 0.717 / 0.694 \\
\rowcolor{RowShade} \cellcolor{white}\multirow{-5}{*}{\textit{Spectral Linear}} & \textbf{Ridge Std} & 769 & \textbf{0.949 / 0.934} & 0.775 / 0.758 & 0.800 / 0.783 & 0.786 / \textbf{0.772} & 0.717 / 0.693 \\
\bottomrule
\end{tabular}%
}
\end{table*}

\begin{table*}[t]
\centering
\caption{\textbf{Component ablations and supervision comparison (PLCC / SRCC).} Top: alignment and readout factors on the primary encoder. Bottom: teacher scores vs.\ official \koniq{} GT MOS across one and five backbones.}
\label{tab:ablation}
\setlength{\tabcolsep}{4.4pt}
\footnotesize
\renewcommand{\arraystretch}{0.85}
\resizebox{\textwidth}{!}{%
\begin{tabular}{llccccccc}
\toprule
Scope & Variant & CoT & Pool & Rank Target & Readout & \koniq{} & OOD6 & Avg7 \\
\midrule
& RALI Baseline & Yes & Equal & None & Prototype & 0.936 / 0.919 & 0.740 / 0.731 & 0.768 / 0.758 \\
& + Token-Length Pool & Yes & Length & None & Prototype & 0.932 / 0.913 & 0.755 / \textbf{0.745} & 0.780 / \textbf{0.769} \\
\multirow{-3}{*}{\textit{Primary Proto.}} & + Teacher Rank & Yes & Length & Teacher & Prototype & \textbf{0.941 / 0.925} & \textbf{0.756} / 0.741 & \textbf{0.782} / 0.768 \\
\midrule
& RALI + Ridge & Yes & Equal & None & Ridge & 0.943 / 0.926 & \textbf{0.775 / 0.760} & 0.799 / \textbf{0.784} \\
& No-CoT Teacher Rank & No & --- & Teacher & Ridge & 0.944 / 0.928 & 0.763 / 0.751 & 0.789 / 0.776 \\
\rowcolor{RowShade} \cellcolor{white}\multirow{-3}{*}{\textit{Primary Ridge}} & \textbf{\orderalign{}} & Yes & Length & Teacher & Ridge & \textbf{0.949 / 0.934} & \textbf{0.775} / 0.758 & \textbf{0.800} / 0.783 \\
\midrule
& Direct-MOS & No & --- & GT MOS & Ridge & \textbf{0.958 / 0.948} & \textbf{0.769} / 0.750 & \textbf{0.796 / 0.778} \\
\multirow{-2}{*}{\textit{Primary MOS}} & \orderalign{}-MOS & Yes & Length & GT MOS & Ridge & 0.954 / 0.942 & \textbf{0.769 / 0.751} & \textbf{0.796 / 0.778} \\
\midrule
& \textbf{\orderalign{}} & Yes & Length & Teacher & Ridge & 0.936 / 0.921 & \textbf{0.738 / 0.720} & \textbf{0.766 / 0.748} \\
\multirow{-2}{*}{\textit{5-Backbone Mean}} & \orderalign{}-MOS & Yes & Length & GT MOS & Ridge & \textbf{0.941 / 0.926} & 0.737 / 0.717 & \textbf{0.766} / 0.747 \\
\bottomrule
\end{tabular}%
}
\end{table*}

\subsection{Cross-Dataset Evaluation}
\label{sec:exp_main}
Table~\ref{tab:main} compares \orderalign{} (CLIP-ViT-L/14@336) with other IQA methods.
Compared with \rali{}$^{\dagger}$, \orderalign{} improves both metrics on all seven datasets, with Avg7 gains of 0.032 in \plcc{} and 0.025 in \srcc{}.
The largest gains occur on \pipal{} (+0.096 in \plcc{} and +0.075 in \srcc{}), followed by \agiqa{} (+0.063 and +0.036, respectively).

Among the non-MLLM methods in Table~\ref{tab:main}, \orderalign{} achieves the highest Avg7 \plcc{} (0.800) and \srcc{} (0.783), exceeding the published \rali{} results by 0.002 and 0.004, respectively.
However, the published \rali{} results are higher than those of \orderalign{} on both metrics for \kadid{}, \csiq{}, and \pipal{}.
On the three in-the-wild datasets and \agiqa{}, \orderalign{} outperforms MUSIQ~\citep{ke2021musiq}, MANIQA~\citep{yang2022maniqa}, CLIP-IQA+~\citep{wang2023clipiqa}, and LIQE~\citep{zhang2023liqe} on both metrics.

\orderalign{} also achieves higher Avg7 \plcc{} and \srcc{} than Compare2Score~\citep{zhu2024compare2score}, Q-Align~\citep{wu2024qalign}, VisualQuality-R1~\citep{wu2025visualqualityr1}, and DeQA-Score~\citep{you2025deqascore}.
At the reported precision, \orderalign{} and its teacher, \qinsight{}, both achieve an Avg7 \srcc{} of 0.783, while their Avg7 \plcc{} values are 0.800 and 0.806, respectively.
The largest \plcc{} gaps in favor of \qinsight{} occur on \csiq{} (0.062) and \kadid{} (0.043).
Among all methods in Table~\ref{tab:main}, \orderalign{} achieves the highest \srcc{} on \spaq{} (0.907) and \livewild{} (0.883).

\subsection{Generalization Across Visual Backbones}
\label{sec:exp_cross8}
We next examine whether the gains over \rali{}$^{\dagger}$ extend to other visual backbones.
For each backbone, we replace the prototype readout in \rali{}$^{\dagger}$ with ridge regression while keeping the visual features fixed (Raw+R in Table~\ref{tab:cross8}).
Comparing Raw+R with \orderalign{} then allows us to evaluate the two alignment strategies with ridge regression as the readout in both cases.

On \koniq{}, \orderalign{} outperforms both \rali{}$^{\dagger}$ and Raw+R in \plcc{} and \srcc{} across all eight backbones.
On the six unseen datasets, \orderalign{} achieves higher mean \plcc{} and \srcc{} than \rali{}$^{\dagger}$ on seven of the eight backbones, with ResNet-50 as the only exception.
Across the eight backbones, the mean OOD6 scores (\plcc{}/\srcc{}) are 0.703/0.682 for \rali{}$^{\dagger}$, 0.718/0.697 for Raw+R, and 0.722/0.702 for \orderalign{}.
For both metrics, the average gain from replacing the readout is larger than the additional gain from changing the alignment strategy.

On the primary encoder, replacing the prototype readout in \rali{}$^{\dagger}$ with ridge regression raises OOD6 \srcc{} from 0.731 to 0.760, slightly above the 0.758 achieved by \orderalign{}.
Compared with Raw+R, \orderalign{} improves both OOD6 metrics on five backbones (CLIP-ViT-B/16, Long-CLIP-L, ConvNeXt-B, DINOv2-L/14, and Swin-B).
On SigLIP2-L/16, \orderalign{}'s OOD6 \plcc{} is 0.003 lower than that of Raw+R and \srcc{} is unchanged at the reported precision, whereas both metrics are lower on ResNet-50.

\subsection{Readouts on Frozen Features}
\label{sec:exp_readout}
To assess the effect of the readout on \orderalign{}, we compare readouts on the same frozen features within each backbone (Table~\ref{tab:readout}).
Our default readout is ridge regression on standardized features (Ridge Std).

On the primary encoder, Ridge Std outperforms the \rali{} prototype readout on both Avg7 metrics (0.800/0.783 vs. 0.782/0.768) and also outperforms both two-layer MLPs.
Among the readouts in Table~\ref{tab:readout}, PCA-512 Ridge achieves the highest OOD6 \plcc{} (0.776) and Avg7 \plcc{} (0.801) on this encoder.
Top-32 SVD Ridge achieves the highest OOD6 \srcc{} (0.763) and Avg7 \srcc{} (0.786).
Across the four vision-language backbones, PCA-512 Ridge achieves the highest mean Avg7 \plcc{} (0.787) and ties with Ridge Raw and Ridge Std in mean Avg7 \srcc{} (0.772) at the reported precision.

We next compare Ridge Std with ridge regression on $\ell_2$-normalized features (Ridge L2 Sphere).
For vision-language backbones, switching from standardization to $\ell_2$ normalization reduces mean Avg7 \plcc{} from 0.786 to 0.779 and \srcc{} from 0.772 to 0.763.
In contrast, for vision-only backbones, mean Avg7 \plcc{} increases from 0.717 to 0.724 and \srcc{} from 0.693 to 0.697.
Within the vision-only group, the two-layer MLP on $\ell_2$-normalized features achieves slightly higher mean Avg7 scores than Ridge L2 Sphere (0.727/0.698 vs. 0.724/0.697).

\subsection{Component Ablations and Sources of Ranking Supervision}
\label{sec:exp_ablation}
Having compared readouts on frozen features, we now examine the effects of rationale pooling and ranking supervision (Table~\ref{tab:ablation}).
With the prototype readout, replacing uniform chunk averaging with token-count-weighted pooling raises OOD6 \plcc{}/\srcc{} from 0.740/0.731 to 0.755/0.745 but lowers both correlations on \koniq{}.
Adding the teacher-derived ranking loss then raises \plcc{}/\srcc{} on \koniq{} from 0.932/0.913 to 0.941/0.925, while OOD6 \plcc{} increases by 0.001 and OOD6 \srcc{} decreases by 0.004.

With ridge regression and teacher-derived ranking supervision, removing image--rationale alignment (No-CoT Teacher Rank) lowers OOD6 \plcc{}/\srcc{} from 0.775/0.758 to 0.763/0.751.
When human MOS is used to derive the ranking targets, \orderalign{}-MOS and Direct-MOS achieve the same OOD6 \plcc{} (0.769), and their OOD6 \srcc{} values differ by only 0.001 (0.751 vs. 0.750).
The two MOS variants also achieve the same Avg7 \plcc{} and \srcc{} at the reported precision (0.796/0.778).

We compare teacher ratings (\orderalign{}) and human MOS (\orderalign{}-MOS) as sources of ranking supervision on five backbones, using the same image--rationale alignment procedure and ridge regression in both cases.
Across these five backbones, \orderalign{}-MOS achieves higher mean \plcc{}/\srcc{} than \orderalign{} on \koniq{} (0.941/0.926 vs. 0.936/0.921) but slightly lower OOD6 scores (0.737/0.717 vs. 0.738/0.720).

\subsection{Readout Size}
\label{sec:exp_efficiency}
At inference time, \orderalign{} requires only the visual encoder and the fitted linear readout.
For the primary encoder, Table~\ref{tab:readout} lists 769 coefficients for Ridge Std and approximately 522,000 parameters for the \rali{} prototype readout.

\section{Conclusion}
\label{sec:conclusion}

In this work, we investigated what a compact visual encoder retains from teacher-generated rationales in NR-IQA.
Through controlled rationale editing and representation probing, we found that correcting negation and polarity errors in the rationales does not consistently improve student performance, while the distilled visual features approximately preserve the relative ordering of images by perceptual quality.
Guided by these findings, we proposed \orderalign{}, a two-stage reasoning-distillation framework that leaves teacher-generated rationales unchanged.
\orderalign{} combines token-count-weighted pooling, image--text contrastive alignment, and ranking supervision from teacher ratings before freezing the visual encoder and fitting a ridge-regularized linear readout to human MOS.
Across seven IQA benchmarks, \orderalign{} achieves the highest average \plcc{} and \srcc{} among the non-MLLM methods in our main comparison while requiring only the visual encoder and linear readout at inference.
Experiments across eight visual backbones further demonstrate the applicability of \orderalign{} and show that the choice of readout affects cross-dataset generalization.
Taken together, our findings highlight the importance of preserving quality ordering during distillation and reliably recovering continuous scores from the learned visual representations.

\bibliographystyle{unsrtnat}
{\small
\bibliography{refs}

\begin{thebibliography}{39}
\providecommand{\natexlab}[1]{#1}
\providecommand{\url}[1]{\texttt{#1}}
\expandafter\ifx\csname urlstyle\endcsname\relax
  \providecommand{\doi}[1]{doi: #1}\else
  \providecommand{\doi}{doi: \begingroup \urlstyle{rm}\Url}\fi

\bibitem[Zhao et~al.(2026)Zhao, Zhang, Li, Li, Zhang, Xue, and
  Zhang]{zhao2026rali}
Shijie Zhao, Xuanyu Zhang, Weiqi Li, Junlin Li, Li~Zhang, Tianfan Xue, and Jian
  Zhang.
\newblock Reasoning as representation: Rethinking visual reinforcement learning
  in image quality assessment.
\newblock In \emph{International Conference on Learning Representations}, 2026.
\newblock URL \url{https://openreview.net/forum?id=DkHt2K1g2Y}.

\bibitem[Zhang et~al.(2023)Zhang, Zhai, Wei, Yang, and Ma]{zhang2023liqe}
Weixia Zhang, Guangtao Zhai, Ying Wei, Xiaokang Yang, and Kede Ma.
\newblock Blind image quality assessment via vision-language correspondence: A
  multitask learning perspective.
\newblock In \emph{Proceedings of the IEEE/CVF Conference on Computer Vision
  and Pattern Recognition}, pages 14071--14081, 2023.
\newblock \doi{10.1109/CVPR52729.2023.01352}.

\bibitem[Li et~al.(2025{\natexlab{a}})Li, Zhang, Zhao, Zhang, Li, Zhang, and
  Zhang]{li2025qinsight}
Weiqi Li, Xuanyu Zhang, Shijie Zhao, Yabin Zhang, Junlin Li, Li~Zhang, and Jian
  Zhang.
\newblock {Q-Insight}: Understanding image quality via visual reinforcement
  learning.
\newblock In \emph{Advances in Neural Information Processing Systems},
  volume~38, pages 41337--41362, 2025{\natexlab{a}}.
\newblock \doi{10.52202/085713-1237}.
\newblock URL
  \url{https://proceedings.neurips.cc/paper_files/paper/2025/hash/3479362c2eb7321ba0490d98eb032772-Abstract-Conference.html}.

\bibitem[Wu et~al.(2025)Wu, Zou, Liang, Zhang, and Ma]{wu2025visualqualityr1}
Tianhe Wu, Jian Zou, Jie Liang, Lei Zhang, and Kede Ma.
\newblock {VisualQuality-R1}: Reasoning-induced image quality assessment via
  reinforcement learning to rank.
\newblock In \emph{Advances in Neural Information Processing Systems},
  volume~38, pages 97982--98005, 2025.
\newblock \doi{10.52202/085713-2947}.
\newblock URL
  \url{https://papers.neurips.cc/paper_files/paper/2025/hash/7f8f7bf2d357a09bdffff04b2e0f5c4e-Abstract-Conference.html}.

\bibitem[Shin et~al.(2024)Shin, Lee, and Kim]{shin2024gol}
Nyeong-Ho Shin, Seon-Ho Lee, and Chang-Su Kim.
\newblock Blind image quality assessment based on geometric order learning.
\newblock In \emph{Proceedings of the IEEE/CVF Conference on Computer Vision
  and Pattern Recognition}, pages 12799--12808, 2024.
\newblock \doi{10.1109/CVPR52733.2024.01216}.

\bibitem[Sonthalia et~al.(2025)Sonthalia, Uselis, and
  Oh]{sonthalia2025rankability}
Ankit Sonthalia, Arnas Uselis, and Seong~Joon Oh.
\newblock On the rankability of visual embeddings.
\newblock In \emph{Advances in Neural Information Processing Systems},
  volume~38, 2025.
\newblock \doi{10.52202/085713-2222}.
\newblock URL
  \url{https://proceedings.neurips.cc/paper_files/paper/2025/hash/5f96a21345c138da929e99871fda138e-Abstract-Conference.html}.

\bibitem[Wu et~al.(2024)Wu, Zhang, Zhang, Chen, Liao, Li, Gao, Wang, Zhang,
  Sun, Yan, Min, Zhai, and Lin]{wu2024qalign}
Haoning Wu, Zicheng Zhang, Weixia Zhang, Chaofeng Chen, Liang Liao, Chunyi Li,
  Yixuan Gao, Annan Wang, Erli Zhang, Wenxiu Sun, Qiong Yan, Xiongkuo Min,
  Guangtao Zhai, and Weisi Lin.
\newblock {Q-Align}: Teaching {LMMs} for visual scoring via discrete
  text-defined levels.
\newblock In \emph{Proceedings of Machine Learning Research}, volume 235, pages
  54015--54029, 2024.
\newblock URL \url{https://proceedings.mlr.press/v235/wu24ah.html}.

\bibitem[You et~al.(2025)You, Cai, Gu, Xue, and Dong]{you2025deqascore}
Zhiyuan You, Xin Cai, Jinjin Gu, Tianfan Xue, and Chao Dong.
\newblock Teaching large language models to regress accurate image quality
  scores using score distribution.
\newblock In \emph{Proceedings of the IEEE/CVF Conference on Computer Vision
  and Pattern Recognition}, pages 14483--14494, 2025.
\newblock \doi{10.1109/CVPR52734.2025.01350}.
\newblock URL
  \url{https://openaccess.thecvf.com/content/CVPR2025/papers/You_Teaching_Large_Language_Models_to_Regress_Accurate_Image_Quality_Scores_CVPR_2025_paper.pdf}.

\bibitem[You et~al.(2024)You, Li, Gu, Yin, Xue, and Dong]{you2024depictqa}
Zhiyuan You, Zheyuan Li, Jinjin Gu, Zhenfei Yin, Tianfan Xue, and Chao Dong.
\newblock Depicting beyond scores: Advancing image quality assessment through
  multi-modal language models.
\newblock In \emph{European Conference on Computer Vision}, 2024.
\newblock URL
  \url{https://www.ecva.net/papers/eccv_2024/papers_ECCV/papers/06356.pdf}.

\bibitem[Hsieh et~al.(2023)Hsieh, Li, Yeh, Nakhost, Fujii, Ratner, Krishna,
  Lee, and Pfister]{hsieh2023distilling}
Cheng-Yu Hsieh, Chun-Liang Li, Chih-kuan Yeh, Hootan Nakhost, Yasuhisa Fujii,
  Alex Ratner, Ranjay Krishna, Chen-Yu Lee, and Tomas Pfister.
\newblock Distilling step-by-step! outperforming larger language models with
  less training data and smaller model sizes.
\newblock In \emph{Findings of the Association for Computational Linguistics:
  ACL 2023}, pages 8003--8017, 2023.
\newblock \doi{10.18653/v1/2023.findings-acl.507}.
\newblock URL \url{https://aclanthology.org/2023.findings-acl.507/}.

\bibitem[Qian et~al.(2026)Qian, Yang, Ma, Che, Lu, Guo, Song, Bian, and
  Yuan]{qian2026qualityutility}
Haolong Qian, Xianliang Yang, Yinuo Ma, Lirong Che, Feng Lu, Ye~Guo, Lei Song,
  Jiang Bian, and Chun Yuan.
\newblock The quality-utility paradox: Why high-reward data impairs small model
  mathematical reasoning.
\newblock In \emph{Proceedings of Machine Learning Research}, volume 306, pages
  101060--101087, 2026.
\newblock URL \url{https://proceedings.mlr.press/v306/qian26l.html}.

\bibitem[Alhamoud et~al.(2025)Alhamoud, Alshammari, Tian, Li, Torr, Kim, and
  Ghassemi]{alhamoud2025negation}
Kumail Alhamoud, Shaden Alshammari, Yonglong Tian, Guohao Li, Philip H.~S.
  Torr, Yoon Kim, and Marzyeh Ghassemi.
\newblock Vision-language models do not understand negation.
\newblock In \emph{Proceedings of the IEEE/CVF Conference on Computer Vision
  and Pattern Recognition}, pages 29612--29622, 2025.
\newblock \doi{10.1109/CVPR52734.2025.02757}.

\bibitem[Zhang et~al.(2024)Zhang, Zhang, Dong, Zang, and
  Wang]{zhang2024longclip}
Beichen Zhang, Pan Zhang, Xiaoyi Dong, Yuhang Zang, and Jiaqi Wang.
\newblock {Long-CLIP}: Unlocking the long-text capability of {CLIP}.
\newblock In \emph{European Conference on Computer Vision}, pages 310--325,
  2024.
\newblock \doi{10.1007/978-3-031-72983-6_18}.
\newblock URL
  \url{https://www.ecva.net/papers/eccv_2024/papers_ECCV/html/6793_ECCV_2024_paper.php}.

\bibitem[Zhu et~al.(2024{\natexlab{a}})Zhu, Wang, Yang, Song, Wu, Wei, and
  Li]{zhu2024longembed}
Dawei Zhu, Liang Wang, Nan Yang, Yifan Song, Wenhao Wu, Furu Wei, and Sujian
  Li.
\newblock {LongEmbed}: Extending embedding models for long context retrieval.
\newblock In \emph{Proceedings of the 2024 Conference on Empirical Methods in
  Natural Language Processing}, pages 802--816. Association for Computational
  Linguistics, 2024{\natexlab{a}}.
\newblock \doi{10.18653/v1/2024.emnlp-main.47}.
\newblock URL \url{https://aclanthology.org/2024.emnlp-main.47/}.

\bibitem[Radford et~al.(2021)Radford, Kim, Hallacy, Ramesh, Goh, Agarwal,
  Sastry, Askell, Mishkin, Clark, Krueger, and Sutskever]{radford2021clip}
Alec Radford, Jong~Wook Kim, Chris Hallacy, Aditya Ramesh, Gabriel Goh,
  Sandhini Agarwal, Girish Sastry, Amanda Askell, Pamela Mishkin, Jack Clark,
  Gretchen Krueger, and Ilya Sutskever.
\newblock Learning transferable visual models from natural language
  supervision.
\newblock In \emph{Proceedings of Machine Learning Research}, volume 139, pages
  8748--8763, 2021.
\newblock URL \url{https://proceedings.mlr.press/v139/radford21a.html}.

\bibitem[Liu et~al.(2017)Liu, van~de Weijer, and Bagdanov]{liu2017rankiqa}
Xialei Liu, Joost van~de Weijer, and Andrew~D. Bagdanov.
\newblock {RankIQA}: Learning from rankings for no-reference image quality
  assessment.
\newblock In \emph{Proceedings of the IEEE International Conference on Computer
  Vision}, pages 1040--1049, 2017.
\newblock \doi{10.1109/ICCV.2017.118}.
\newblock URL
  \url{https://openaccess.thecvf.com/content_ICCV_2017/papers/Liu_RankIQA_Learning_From_ICCV_2017_paper.pdf}.

\bibitem[Li et~al.(2026)Li, Zhang, Xu, Xu, Min, Chen, and Zhai]{li2026leaf}
Xinyue Li, Zhichao Zhang, Zhiming Xu, Shubo Xu, Xiongkuo Min, Yitong Chen, and
  Guangtao Zhai.
\newblock Decoupling perception and calibration: Label-efficient image quality
  assessment framework, 2026.
\newblock URL \url{https://arxiv.org/abs/2601.20689}.

\bibitem[Nema et~al.(2026)Nema, Sureddi, Lin, and Bovik]{nema2026direction}
Arpita Nema, Rajesh Sureddi, Weisi Lin, and Alan~C. Bovik.
\newblock Is one direction enough? visual embedding rankability for image
  quality assessment, 2026.
\newblock URL \url{https://arxiv.org/abs/2612.19151}.

\bibitem[Madhusudana et~al.(2022)Madhusudana, Birkbeck, Wang, Adsumilli, and
  Bovik]{madhusudana2022contrique}
Pavan~C. Madhusudana, Neil Birkbeck, Yilin Wang, Balu Adsumilli, and Alan~C.
  Bovik.
\newblock Image quality assessment using contrastive learning.
\newblock \emph{IEEE Transactions on Image Processing}, 31:\penalty0
  4149--4161, 2022.
\newblock \doi{10.1109/TIP.2022.3181496}.
\newblock URL \url{https://ieeexplore.ieee.org/document/9796010}.

\bibitem[Hosu et~al.(2020)Hosu, Lin, Szir{\'a}nyi, and Saupe]{hosu2020koniq}
Vlad Hosu, Hanhe Lin, Tam{\'a}s Szir{\'a}nyi, and Dietmar Saupe.
\newblock {KonIQ-10k}: An ecologically valid database for deep learning of
  blind image quality assessment.
\newblock \emph{IEEE Transactions on Image Processing}, 29:\penalty0
  4041--4056, 2020.
\newblock \doi{10.1109/TIP.2020.2967829}.

\bibitem[Hastie(2020)]{hastie2020ridge}
Trevor Hastie.
\newblock Ridge regularization: An essential concept in data science.
\newblock \emph{Technometrics}, 62\penalty0 (4):\penalty0 426--433, 2020.
\newblock \doi{10.1080/00401706.2020.1791959}.

\bibitem[Li et~al.(2024{\natexlab{a}})Li, Hu, Zheng, Zhang, Zhang, Zheng, Li,
  Shen, Liu, Dai, and Ji]{li2024csiqa}
Xudong Li, Runze Hu, Jingyuan Zheng, Yan Zhang, Shengchuan Zhang, Xiawu Zheng,
  Ke~Li, Yunhang Shen, Yutao Liu, Pingyang Dai, and Rongrong Ji.
\newblock Integrating global context contrast and local sensitivity for blind
  image quality assessment.
\newblock In \emph{Proceedings of Machine Learning Research}, volume 235, pages
  27920--27941, 2024{\natexlab{a}}.
\newblock URL \url{https://proceedings.mlr.press/v235/li24ac.html}.

\bibitem[Li et~al.(2025{\natexlab{b}})Li, Nie, Zhang, Hu, Li, Zheng, and
  Cao]{li2025shdiqa}
Xudong Li, Wenjie Nie, Yan Zhang, Runze Hu, Ke~Li, Xiawu Zheng, and Liujuan
  Cao.
\newblock Distilling spatially-heterogeneous distortion perception for blind
  image quality assessment.
\newblock In \emph{Proceedings of the IEEE/CVF Conference on Computer Vision
  and Pattern Recognition}, pages 2344--2354, 2025{\natexlab{b}}.
\newblock \doi{10.1109/CVPR52734.2025.00224}.
\newblock URL
  \url{https://openaccess.thecvf.com/content/CVPR2025/papers/Li_Distilling_Spatially-Heterogeneous_Distortion_Perception_for_Blind_Image_Quality_Assessment_CVPR_2025_paper.pdf}.

\bibitem[Zhu et~al.(2024{\natexlab{b}})Zhu, Wu, Li, Zhang, Chen, Zhu, Fang,
  Zhai, Lin, and Wang]{zhu2024compare2score}
Hanwei Zhu, Haoning Wu, Yixuan Li, Zicheng Zhang, Baoliang Chen, Lingyu Zhu,
  Yuming Fang, Guangtao Zhai, Weisi Lin, and Shiqi Wang.
\newblock Adaptive image quality assessment via teaching large multimodal model
  to compare.
\newblock In \emph{Advances in Neural Information Processing Systems},
  volume~37, pages 32611--32629, 2024{\natexlab{b}}.
\newblock \doi{10.52202/079017-1024}.
\newblock URL
  \url{https://proceedings.neurips.cc/paper_files/paper/2024/hash/393367b4ccf1d56e51276243d5cb85c4-Abstract-Conference.html}.

\bibitem[Mittal et~al.(2013)Mittal, Soundararajan, and Bovik]{mittal2013niqe}
Anish Mittal, Rajiv Soundararajan, and Alan~C. Bovik.
\newblock Making a {Completely Blind} image quality analyzer.
\newblock \emph{IEEE Signal Processing Letters}, 20\penalty0 (3):\penalty0
  209--212, 2013.
\newblock \doi{10.1109/LSP.2012.2227726}.

\bibitem[Ke et~al.(2021)Ke, Wang, Wang, Milanfar, and Yang]{ke2021musiq}
Junjie Ke, Qifei Wang, Yilin Wang, Peyman Milanfar, and Feng Yang.
\newblock {MUSIQ}: Multi-scale image quality transformer.
\newblock In \emph{Proceedings of the IEEE/CVF International Conference on
  Computer Vision}, pages 5128--5137, 2021.
\newblock \doi{10.1109/ICCV48922.2021.00510}.

\bibitem[Yang et~al.(2022)Yang, Wu, Shi, Lao, Gong, Cao, Wang, and
  Yang]{yang2022maniqa}
Sidi Yang, Tianhe Wu, Shuwei Shi, Shanshan Lao, Yuan Gong, Mingdeng Cao, Jiahao
  Wang, and Yujiu Yang.
\newblock {MANIQA}: Multi-dimension attention network for no-reference image
  quality assessment.
\newblock In \emph{Proceedings of the IEEE/CVF Conference on Computer Vision
  and Pattern Recognition Workshops}, pages 1190--1199, 2022.
\newblock \doi{10.1109/CVPRW56347.2022.00126}.

\bibitem[Wang et~al.(2023)Wang, Chan, and Loy]{wang2023clipiqa}
Jianyi Wang, Kelvin C.~K. Chan, and Chen~Change Loy.
\newblock Exploring {CLIP} for assessing the look and feel of images.
\newblock \emph{Proceedings of the AAAI Conference on Artificial Intelligence},
  37\penalty0 (2):\penalty0 2555--2563, 2023.
\newblock \doi{10.1609/aaai.v37i2.25353}.

\bibitem[Fang et~al.(2020)Fang, Zhu, Zeng, Ma, and Wang]{fang2020spaq}
Yuming Fang, Hanwei Zhu, Yan Zeng, Kede Ma, and Zhou Wang.
\newblock Perceptual quality assessment of smartphone photography.
\newblock In \emph{Proceedings of the IEEE/CVF Conference on Computer Vision
  and Pattern Recognition}, pages 3674--3683, 2020.
\newblock \doi{10.1109/CVPR42600.2020.00373}.

\bibitem[Ghadiyaram and Bovik(2016)]{ghadiyaram2016livewild}
Deepti Ghadiyaram and Alan~C. Bovik.
\newblock Massive online crowdsourced study of subjective and objective picture
  quality.
\newblock \emph{IEEE Transactions on Image Processing}, 25\penalty0
  (1):\penalty0 372--387, 2016.
\newblock \doi{10.1109/TIP.2015.2500021}.

\bibitem[Lin et~al.(2019)Lin, Hosu, and Saupe]{lin2019kadid}
Hanhe Lin, Vlad Hosu, and Dietmar Saupe.
\newblock {KADID-10k}: A large-scale artificially distorted {IQA} database.
\newblock In \emph{Eleventh International Conference on Quality of Multimedia
  Experience}, pages 1--3, 2019.
\newblock \doi{10.1109/QoMEX.2019.8743252}.

\bibitem[Larson and Chandler(2010)]{larson2010csiq}
Eric~C. Larson and Damon~M. Chandler.
\newblock Most apparent distortion: Full-reference image quality assessment and
  the role of strategy.
\newblock \emph{Journal of Electronic Imaging}, 19\penalty0 (1):\penalty0
  011006, 2010.
\newblock \doi{10.1117/1.3267105}.

\bibitem[Gu et~al.(2020)Gu, Cai, Chen, Ye, Ren, and Dong]{gu2020pipal}
Jinjin Gu, Haoming Cai, Haoyu Chen, Xiaoxing Ye, Jimmy~S. Ren, and Chao Dong.
\newblock {PIPAL}: A large-scale image quality assessment dataset for
  perceptual image restoration.
\newblock In \emph{Computer Vision -- ECCV 2020}, pages 633--651, 2020.
\newblock \doi{10.1007/978-3-030-58621-8_37}.

\bibitem[Li et~al.(2024{\natexlab{b}})Li, Zhang, Wu, Sun, Min, Liu, Zhai, and
  Lin]{li2024agiqa}
Chunyi Li, Zicheng Zhang, Haoning Wu, Wei Sun, Xiongkuo Min, Xiaohong Liu,
  Guangtao Zhai, and Weisi Lin.
\newblock {AGIQA-3K}: An open database for {AI}-generated image quality
  assessment.
\newblock \emph{IEEE Transactions on Circuits and Systems for Video
  Technology}, 34\penalty0 (8):\penalty0 6833--6846, 2024{\natexlab{b}}.
\newblock \doi{10.1109/TCSVT.2023.3319020}.

\bibitem[Tschannen et~al.(2025)Tschannen, Gritsenko, Wang, Naeem,
  Alabdulmohsin, Parthasarathy, Evans, Beyer, Xia, Mustafa, H{\'e}naff,
  Harmsen, Steiner, and Zhai]{tschannen2025siglip2}
Michael Tschannen, Alexey Gritsenko, Xiao Wang, Muhammad~Ferjad Naeem, Ibrahim
  Alabdulmohsin, Nikhil Parthasarathy, Talfan Evans, Lucas Beyer, Ye~Xia, Basil
  Mustafa, Olivier H{\'e}naff, Jeremiah Harmsen, Andreas Steiner, and Xiaohua
  Zhai.
\newblock {SigLIP 2}: Multilingual vision-language encoders with improved
  semantic understanding, localization, and dense features.
\newblock arXiv preprint arXiv:2502.14786, 2025.
\newblock URL \url{https://arxiv.org/abs/2502.14786}.

\bibitem[Liu et~al.(2022)Liu, Mao, Wu, Feichtenhofer, Darrell, and
  Xie]{liu2022convnext}
Zhuang Liu, Hanzi Mao, Chao-Yuan Wu, Christoph Feichtenhofer, Trevor Darrell,
  and Saining Xie.
\newblock A {ConvNet} for the 2020s.
\newblock In \emph{Proceedings of the IEEE/CVF Conference on Computer Vision
  and Pattern Recognition}, pages 11966--11976, 2022.
\newblock \doi{10.1109/CVPR52688.2022.01167}.

\bibitem[Oquab et~al.(2024)Oquab, Darcet, Moutakanni, Vo, Szafraniec, Khalidov,
  Fernandez, Haziza, Massa, El-Nouby, Assran, Ballas, Galuba, Howes, Huang, Li,
  Misra, Rabbat, Sharma, Synnaeve, Xu, Jegou, Mairal, Labatut, Joulin, and
  Bojanowski]{oquab2024dinov2}
Maxime Oquab, Timoth{\'e}e Darcet, Th{\'e}o Moutakanni, Huy~V. Vo, Marc
  Szafraniec, Vasil Khalidov, Pierre Fernandez, Daniel Haziza, Francisco Massa,
  Alaaeldin El-Nouby, Mahmoud Assran, Nicolas Ballas, Wojciech Galuba, Russell
  Howes, Po-Yao Huang, Shang-Wen Li, Ishan Misra, Michael Rabbat, Vasu Sharma,
  Gabriel Synnaeve, Hu~Xu, Herv{\'e} Jegou, Julien Mairal, Patrick Labatut,
  Armand Joulin, and Piotr Bojanowski.
\newblock {DINOv2}: Learning robust visual features without supervision.
\newblock \emph{Transactions on Machine Learning Research}, 2024.
\newblock URL \url{https://openreview.net/forum?id=a68SUt6zFt}.

\bibitem[Liu et~al.(2021)Liu, Lin, Cao, Hu, Wei, Zhang, Lin, and
  Guo]{liu2021swin}
Ze~Liu, Yutong Lin, Yue Cao, Han Hu, Yixuan Wei, Zheng Zhang, Stephen Lin, and
  Baining Guo.
\newblock {Swin Transformer}: Hierarchical vision transformer using shifted
  windows.
\newblock In \emph{Proceedings of the IEEE/CVF International Conference on
  Computer Vision}, pages 9992--10002, 2021.
\newblock \doi{10.1109/ICCV48922.2021.00986}.

\bibitem[He et~al.(2016)He, Zhang, Ren, and Sun]{he2016resnet}
Kaiming He, Xiangyu Zhang, Shaoqing Ren, and Jian Sun.
\newblock Deep residual learning for image recognition.
\newblock In \emph{Proceedings of the IEEE Conference on Computer Vision and
  Pattern Recognition}, pages 770--778, 2016.
\newblock \doi{10.1109/CVPR.2016.90}.

\end{thebibliography}
}
\end{document}